\documentclass[letterpaper, 10 pt, conference]{ieeeconf}  

\IEEEoverridecommandlockouts                              

\usepackage[hyphens]{url}
\usepackage{graphicx}
\usepackage{cite}
\usepackage{caption}
\usepackage{xcolor}
\usepackage{algorithm}
\usepackage{algorithmic}
\usepackage{newfloat}
\usepackage{listings}
\usepackage{amsmath,amssymb}
\usepackage{pifont}
\usepackage{adjustbox}
\usepackage{tabularx}
\usepackage{tikz}
\usepackage{booktabs}
\usepackage{multirow}
\usepackage{marvosym} 
\usepackage[
    colorlinks=true,    
    urlcolor=blue,      
    linkcolor=blue,     
    citecolor=blue      
]{hyperref}

\DeclareCaptionStyle{ruled}{labelfont=normalfont,labelsep=colon,strut=off}
\floatstyle{ruled}
\newfloat{listing}{tb}{lst}{}
\floatname{listing}{Listing}

\title{RoadSplat: Feed-forward Road Surface Reconstruction \\ with Meshgrid Gaussian}

\author{Dahang Huang$^{1,2}$, Kangwei Liu$^{2\dagger}$, Bo Zheng$^{2}$, 
        Jianbin Chen$^2$, \\ Shaohua Qian$^2$, Wang Chengliang$^{1*}$, Fan Ren$^2$, Yifeng Pan$^2$, Ji Tao$^2$
\thanks{$^{1}$Chongqing University}%
\thanks{$^{2}$Chongqing Chang'an Technology Co., Ltd.}%
\thanks{$\dagger$Project leader.}
\thanks{$*$Corresponding author.}
}

\begin{document}

\maketitle
\thispagestyle{empty}
\pagestyle{empty}

\begin{abstract}
Accurate 3D road reconstruction is crucial for autonomous driving. Recent 3D Gaussian Splatting (3DGS) methods achieve high-fidelity rendering but rely on time-consuming per-scene optimization. Feed-forward architectures bypass this bottleneck but predict unconstrained primitives, causing severe geometric fragmentation on texture-less asphalt. To resolve this, we propose RoadSplat, an optimization-free, feed-forward 3DGS framework. RoadSplat introduces a strong geometric prior by anchoring Gaussian primitives to a trajectory-guided reference meshgrid. Furthermore, a height-adaptive pillar sampling mechanism lifts multi-view features into a structured Bird's-Eye-View (BEV) representation. This design robustly recovers the true 3D topology and decodes physical attributes in a single forward pass. Extensive experiments on large-scale datasets demonstrate that RoadSplat achieves state-of-the-art rendering fidelity and geometric consistency. By eliminating per-scene optimization, our method delivers a superior accuracy-efficiency trade-off while simultaneously outputting  accurate 2D semantic maps. Our project page is at \url{https://zackh2002.github.io/RoadSplat_HomePage/}.
\end{abstract}


\section{Introduction}
\label{introduction}

The rapid development of autonomous driving technology significantly increases the demand for accurate road surface reconstruction~\cite{yan2024street,zhou2024drivinggaussian,tancik2022block}. This task aims to recover precise geometric and texture information of driving areas from vehicle-mounted video data. It primarily focuses on modeling road regions, lane lines, and surface markings. High-fidelity reconstructions serve as a fundamental proxy for advanced downstream applications. Specifically, they are extensively used for high-definition (HD) map construction and scalable auto-labeling~\cite{lowens2025pseudomaptrainer,MapTR,li2022hdmapnet}. Furthermore, projecting these surfaces into Bird's-Eye View (BEV) spaces provides essential geometric support for perception tasks~\cite{zhao2023rsrd}. Therefore, maintaining both the geometric structural integrity and the real-time processing capability of road surfaces is paramount.

While optimization-based 3D Gaussian Splatting (3DGS) achieves high-fidelity reconstruction~\cite{kerbl20233d}, its reliance on time-consuming per-scene optimization is impractical for large-scale, dynamic road environments. To address this, recent generalizable models shift towards feed-forward inference paradigms~\cite{wang2025vggt,jiang2025anysplat,chen2025dggt,chen2024mvsplat}. However, without explicit spatial constraints, these methods suffer from severe structural degradation on expansive roads, often collapsing into discrete point clouds with visible voids. This stems from the under-utilization of anisotropic Gaussian properties, making it difficult to disentangle flat road geometry from complex surface appearance.
\begin{figure}[t]

    \centering

    \includegraphics[width=\linewidth]{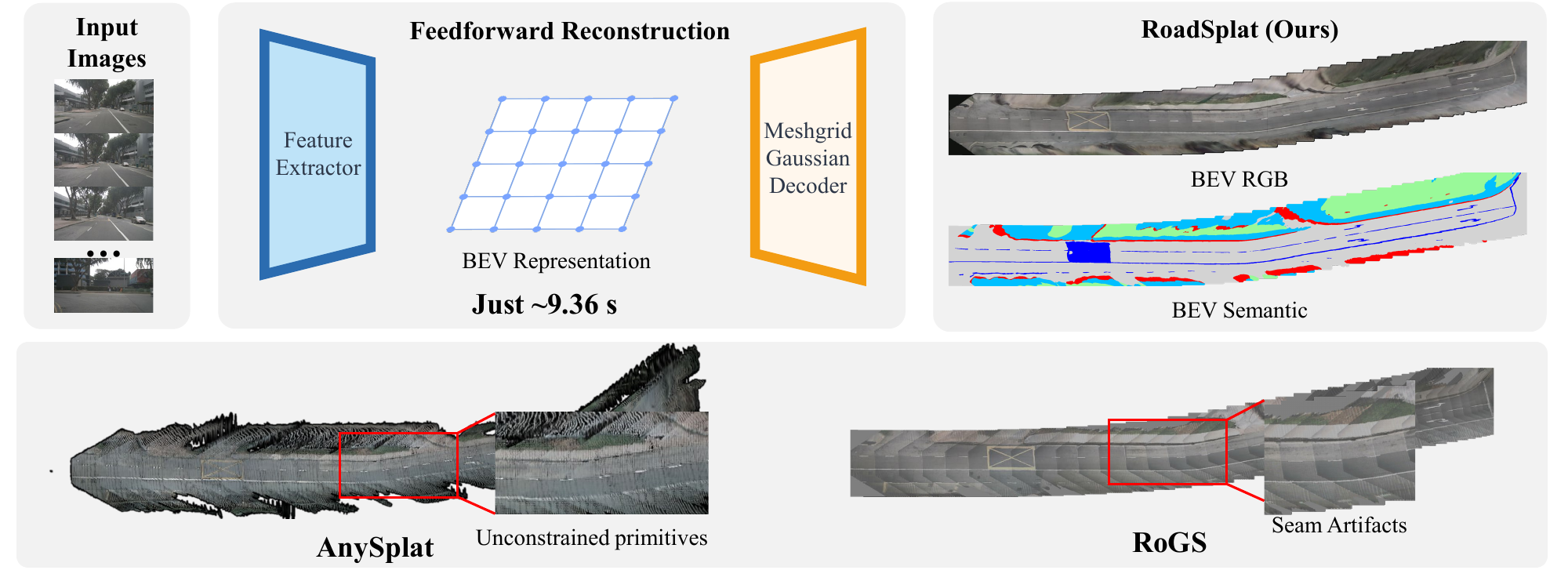}

    \caption{Fast and continuous road surface reconstruction via RoadSplat. Compared to optimization-based or unconstrained generalizable methods, our feed-forward framework achieves seamless, continuous reconstruction while entirely eliminating the need for iterative per-scene optimization.}

    \label{fig:teaser}

\end{figure}
The underlying cause of this fragmentation lies in the ill-posed nature of regressing unconstrained 3D primitives from sparse views~\cite{yu2021pixelnerf,chen2021mvsnerf}. However, autonomous driving scenes possess a strong topological prior: road surfaces maintain local continuity and a predictable spatial relationship with the camera trajectory. This suggests that injecting structural inductive biases—specifically anchoring representations to a physical layout—fundamentally resolves primitive collapse. Accordingly, lifting multi-view features into a structure-aligned Bird's-Eye-View (BEV) space via vertical pillar sampling offers a robust constraint to bridge sparse 2D observations and continuous 3D geometry~\cite{lang2019pointpillars}.

In this paper, we propose RoadSplat, a novel feed-forward framework that reconstructs seamless road surfaces via Meshgrid Gaussians. Instead of regressing unconstrained point clouds, RoadSplat initializes a uniform spatial grid anchored to the camera's trajectory and constrained by its fixed ground-height prior. To capture rich spatial context, we introduce a pillar sampling mechanism that lifts multi-view features into a structured 3D representation by aggregating information along the vertical axis of each grid vertex. Gaussian attributes (e.g., scaling, rotation, opacity) are then directly decoded from this structure-aligned feature space. This explicitly bounds the spatial distribution of Gaussians, transforming the reconstruction into a constrained attribute-filling problem that ensures rigorous surface continuity.

Extensive experiments on large-scale autonomous driving datasets demonstrate that RoadSplat achieves state-of-the-art rendering quality and geometric accuracy. By leveraging the meshgrid prior, our method effectively eliminates the close-up artifacts and structural gaps that plague previous generalizable methods. Furthermore, by fundamentally bypassing iterative per-scene optimization, RoadSplat achieves a superior accuracy-efficiency trade-off, while seamlessly outputting artifact-free BEV semantic masks to support downstream perception tasks such as auto-labeling.

\begin{itemize}

\item We propose RoadSplat, an optimization-free 3DGS framework that shifts the feed-forward reconstruction paradigm from regressing unconstrained point clouds to learning structured Meshgrid Gaussians, effectively introducing a strong geometric prior for large-scale scenes.

\item We design a height-adaptive pillar sampling mechanism coupled with a camera-trajectory-guided grid. This efficiently lifts multi-view perspective features into a spatially aligned BEV representation, enabling the direct and robust decoding of physical surfel attributes.

\item Extensive experiments demonstrate that RoadSplat significantly outperforms existing baselines in rendering fidelity and geometric consistency. By eliminating per-scene optimization, it achieves a superior accuracy-efficiency trade-off while seamlessly outputting high-quality semantic maps for downstream perception.

\end{itemize}

\begin{figure*}
  \centering
  \includegraphics[width=\textwidth]{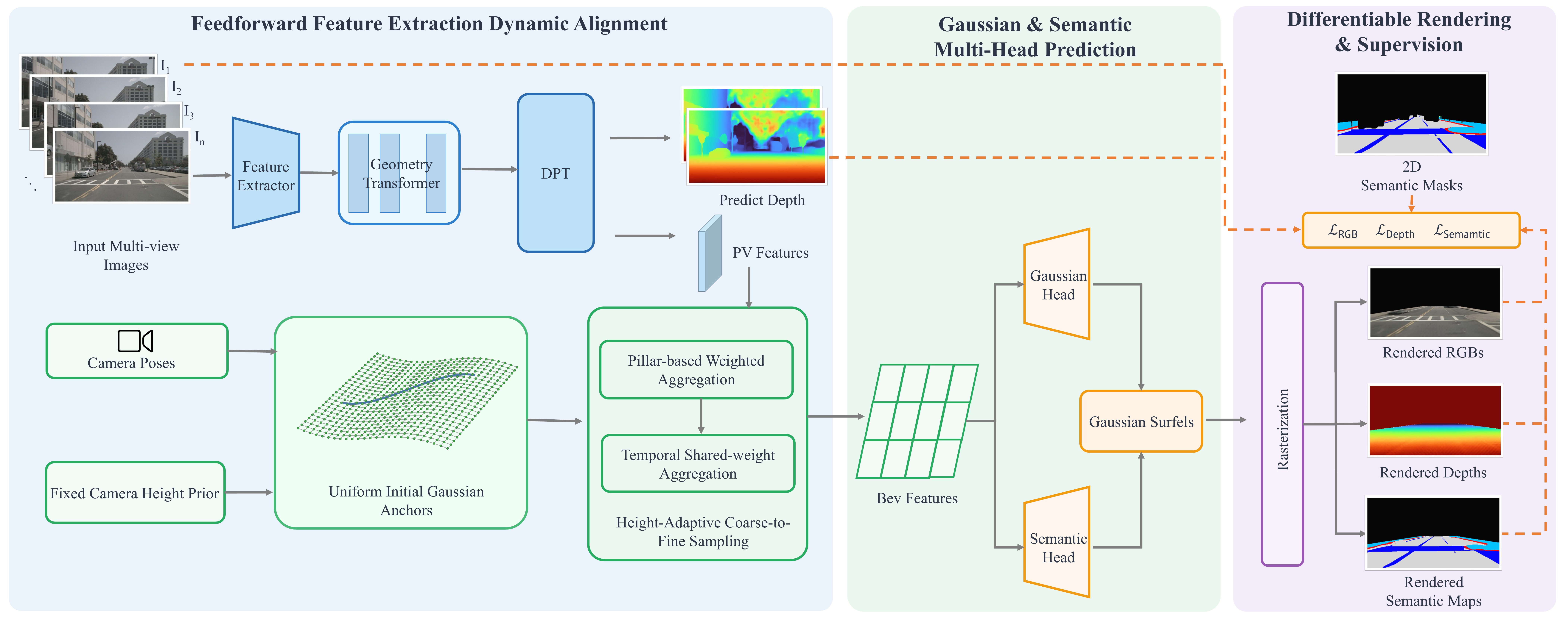}
  \caption{Overall Architecture. The left side shows the feedforward feature extraction and dynamic BEV alignment. Multi-view perspective features are extracted and lifted into a structured BEV space, where a dynamic height refinement module aligns them onto a trajectory-guided meshgrid. The middle demonstrates the parallel multi-head prediction, where a Gaussian head and a semantic head decode physical surfel attributes and semantic features simultaneously. Finally, the differentiable rendering module rasterizes these primitives to output high-fidelity RGB, depth, and semantic maps under multi-task supervision.}
  \label{fig:pipeline}
\end{figure*}
\section{Related Work}
\label{sec:related_work}

\subsection{Novel View Synthesis via Gaussian Splatting}

Reconstructing 3D scenes traditionally relies on SfM and MVS~\cite{schonberger2016structure,schonberger2016pixelwise,yao2018mvsnet}, which struggle on texture-less asphalt due to their strict dependence on photometric consistency. Implicit NeRFs~\cite{mildenhall2021nerf,barron2022mip} bypass this limitation but are prohibitively slow. While 3D Gaussian Splatting (3DGS)~\cite{kerbl20233d} achieves real-time rendering using explicit primitives, it still requires hours of per-scene optimization. To accelerate this, recent feed-forward 3DGS models~\cite{charatan2024pixelsplat,wang2025vggt,jiang2025anysplat,chen2025dggt} predict primitives directly from sparse inputs. However, without explicit spatial constraints, these unconstrained primitives often collapse into fragmented point clouds on expansive roads.
RoadSplat addresses this degradation by anchoring Gaussian parameters to a geometry-informed reference plane, disentangling flat road geometry from complex surface appearance.

\subsection{Road Surface Reconstruction}

Existing road reconstruction methods face significant trade-offs between efficiency and geometric accuracy. Mesh-based optimization methods like RoMe~\cite{mei2024rome} and EMIE-MAP~\cite{wu2024emie} produce detailed results but are prohibitively slow for fleet-level scaling. 3D Occupancy Networks~\cite{tian2023occ3d} enable dense modeling, yet their discrete voxels fundamentally limit high-fidelity texture rendering. Recent Gaussian-based road models like RoGS~\cite{feng2024rogs} improve rendering speed but still rely on time-consuming per-scene fitting. While BEV-GS~\cite{wu2025bev} introduces feed-forward BEV generation, its single-frame nature struggles with temporal consistency and dynamic occlusions. In contrast, RoadSplat provides a purely feed-forward, physically constrained architecture via a meshgrid prior, enabling rapid, artifact-free reconstruction across driving sequences without per-sequence optimization.
\subsection{Image-to-BEV Lifting}

Structured representations are essential to regularize 3D regression. Early Inverse Perspective Mapping (IPM)~\cite{mallot1991inverse,aly2008real} strictly assumes planar roads, causing severe distortion on uneven surfaces. Modern perception relies on learning-based BEV lifting, utilizing depth estimation~\cite{philion2020lift} or cross-attention~\cite{li2024bevformer} to map 2D features into 3D spaces. While highly successful in semantic perception, these techniques are rarely optimized for high-fidelity geometric rendering. RoadSplat bridges this gap by integrating a novel height-adaptive pillar sampling mechanism into the 3DGS pipeline. Instead of planar projections, we dynamically aggregate multi-view features along vertical pillars to regress bounded elevation offsets, structurally recovering the true 3D road topology with rigorous continuity.

\section{Method}

We present RoadSplat, a fully feed-forward 3D Gaussian Splatting (3DGS) framework designed for the high-fidelity reconstruction of large-scale road scenes from multi-view or sequential images. As illustrated in Fig.~\ref{fig:pipeline}, our architecture abandons the traditional reliance on Structure-from-Motion (SfM) and instead adopts a three-stage pipeline: (i) a feed-forward feature extraction and dynamic alignment module that maps perspective features to a unified Bird's-Eye-View (BEV) space; (ii) a multi-head predictor that decodes physical surfel attributes and semantic representations in parallel; and (iii) a differentiable rendering stage that facilitates end-to-end optimization via multi-task supervision. This design enables efficient and physically consistent 3D reconstruction within a single forward pass.

\subsection{Feature Extraction \& Alignment}
\label{sec:alignment}

\textbf{Joint Feature and Depth Extraction.} 
Given input multi-view images $\mathbf{I} = \{I_1, I_2, \dots, I_n\}$, we extract visual representations and geometry simultaneously via a unified VGGT backbone~\cite{wang2025vggt}. The images are encoded by a DINO-pretrained Vision Transformer and refined via alternating attention to capture long-range multi-view dependencies~\cite{oquab2024dinov2}. A Dense Prediction Transformer (DPT) head~\cite{ranftl2021vision} decodes these tokens into dense Perspective View (PV) feature maps $\mathbf{F}_{pv} \in \mathbb{R}^{n \times C \times H \times W}$ and a corresponding depth prior $\mathbf{D}_{pred}$. This joint formulation inherently couples semantic feature abstraction with 3D scene geometry.

\begin{figure}[t]
    \centering
    \includegraphics[width=\linewidth]{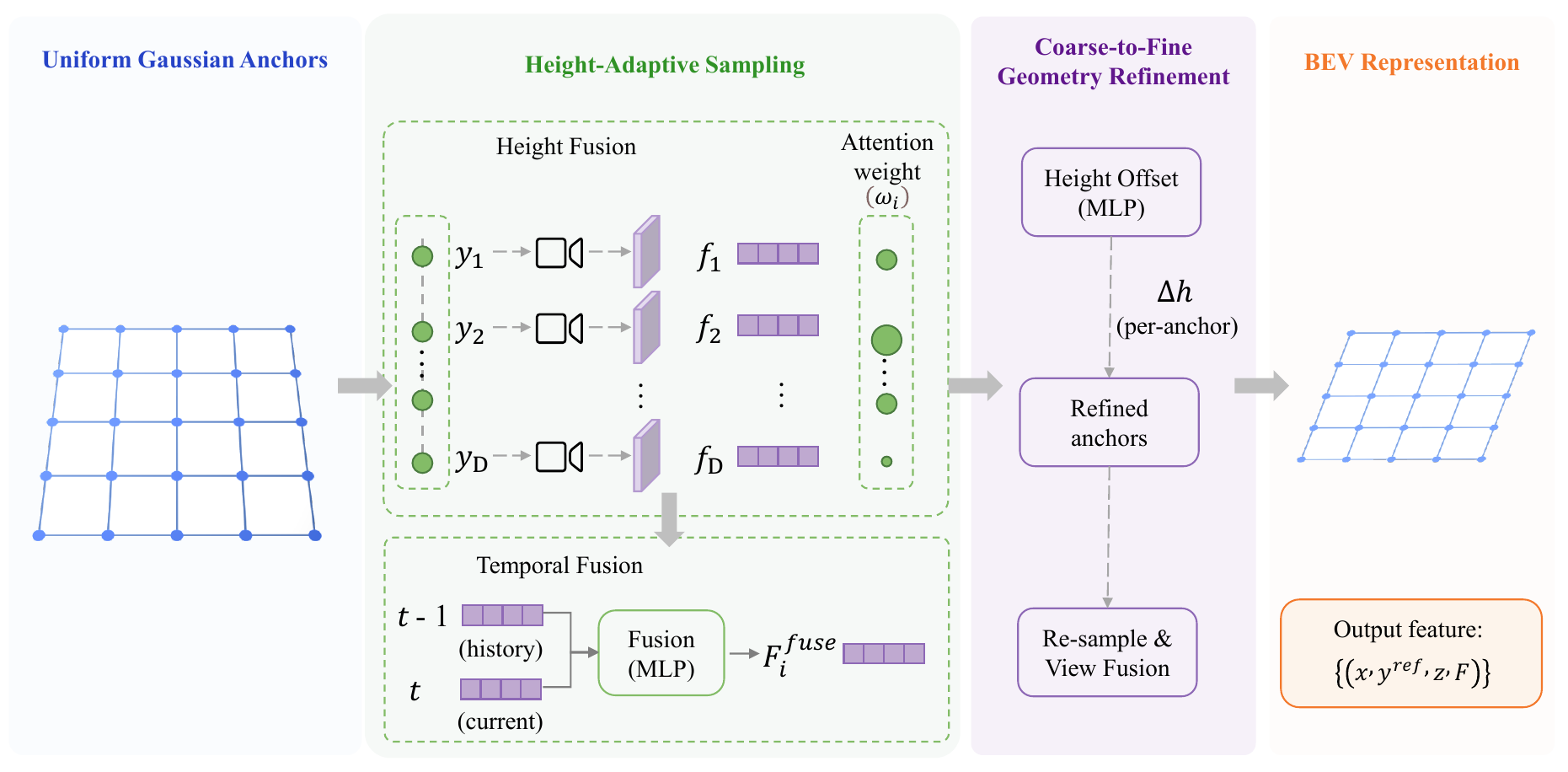}
    \caption{\textbf{Height-Adaptive Coarse-to-Fine Alignment.} To resolve elevation ambiguity, we aggregate multi-view features via height-adaptive pillar sampling and temporal fusion. A bounded offset $\Delta Z$ is then regressed to recover the true 3D surface topology, enabling precise BEV feature resampling.}
    \label{fig:height_adaptive}
\end{figure}

\textbf{Geometry Prior Initialization.} 
Inspired by RoGS~\cite{feng2024rogs}, we distribute 3D Gaussian anchors over a trajectory-guided reference meshgrid. Projecting the camera trajectory onto the $XY$-plane, we partition the region into a uniform grid $\mathcal{G} = \{ \mathbf{u}_j = (x_j, y_j, z_0)^\top \in \mathbb{R}^3 \}_{j=1}^M$, where $(x_j, y_j)$ denotes the spatial vertex coordinate and $z_0$ represents a fixed camera-to-ground height prior assuming a locally planar topology. This structured initialization enables the network to focus strictly on learning subtle topographic refinements rather than unconstrained spatial layouts.

\textbf{Height-Adaptive Coarse-to-Fine Sampling.} 
To relax the strict planar assumption and capture true road undulations (e.g., slopes and curbs), we lift PV features into the structure-aligned BEV space via a coarse-to-fine dynamic alignment pipeline (Fig.~\ref{fig:height_adaptive}).

\textbf{Coarse Pillar-based Aggregation.} 
For each grid anchor $\mathbf{u}_j$, we construct a vertical pillar of $K$ discrete points along the elevation axis: $\mathbf{P}_j = \{ \mathbf{p}_{j,k} = \mathbf{u}_j + (0, 0, h_k)^\top \}_{k=1}^K$, where $h_k \in [-H_{\max}, H_{\max}]$. These points are projected onto the PV feature maps via the camera projection matrix $\mathbf{K}_v [\mathbf{R}_v | \mathbf{t}_v]$. To resolve elevation ambiguity without uniform averaging, an attention-based MLP predicts Softmax-normalized weights over the sampled features and their relative elevations:
\begin{equation}
\begin{aligned}
    w_{j,k} &= \text{Softmax}_k\left( \text{MLP}(\mathbf{f}_{j,k}, h_k) \right), \\
    \mathbf{f}^{\text{coarse}}_j &= \sum_{k=1}^K w_{j,k} \, \mathbf{F}_{pv}\left(\pi_v(\mathbf{p}_{j,k})\right)
\end{aligned}
\end{equation}
where $\pi_v(\cdot)$ denotes the perspective projection onto view $v$, consolidating the vertical column into a contextually descriptive feature vector.

\textbf{Fine-Grained Resampling \& View Fusion.} To eliminate rendering artifacts from coarse pillar features, we re-project the refined 3D coordinates $u_j^*$ onto valid perspective feature maps $\mathcal{V}_j$ to resample contextual features $\{\tilde{f}_{j,v}\}_{v \in \mathcal{V}_j}$ via bilinear interpolation. We first aggregate these multi-view features into a spatial consensus representation $\tilde{f}_j^{curr}$:
\begin{equation}
\begin{aligned}
    w_{j,v} &= \text{Softmax}_v \left( \text{MLP}_{sp}(\tilde{f}_{j,v}) \right), \\
    \tilde{f}_j^{curr} &= \sum_{v \in \mathcal{V}_j} w_{j,v} \tilde{f}_{j,v}.
\end{aligned}
\label{eq:spatial_fusion}
\end{equation}

In dynamic driving scenes, perspective views are often corrupted by moving obstacles or extreme grazing angles. To robustly resolve occlusions, rather than using the historical feature $f_j^{prev}$ merely as an attention query, we introduce an adaptive gating weight $\beta_j \in (0, 1)^C$ to perform a convex combination between current and historical states:
\begin{equation}
\begin{aligned}
    \beta_j &= \text{Sigmoid} \left( \text{MLP}_{gate} \left( [\tilde{f}_j^{curr} \,||\, f_j^{prev}] \right) \right), \\
    f_j^{BEV} &= \beta_j \odot \tilde{f}_j^{curr} + (1 - \beta_j) \odot f_j^{prev}.
\end{aligned}
\label{eq:temporal_fusion}
\end{equation}
Here, $[||]$ and $\odot$ denote concatenation and the Hadamard product, respectively. When current views are severely occluded ($\beta_j \to 0$), the network dynamically downweights corrupted observations and preserves the historical surface memory $f_j^{prev}$, ensuring a topologically complete and temporally consistent BEV representation $f_j^{BEV}$.

\subsection{Gaussian \& Semantic Multi-Head Prediction}
\label{sec:prediction}

Given the height-aligned BEV features from the previous stage, we employ parallel Multi-Layer Perceptron (MLP) heads to decode the physical and semantic attributes for each Gaussian anchor. To better represent the thin-layer topology of road surfaces, we parameterize the 3D Gaussians as \textit{surfel-like} primitives with specific geometric constraints~\cite{huang20242d}.

\textbf{Physical Attribute Prediction.} The Gaussian head decodes scales, rotation, color, and opacity for each anchor $\mathbf{u}_j^*$. To structurally enforce the thin-layer topology of roads, we decouple scaling $\mathbf{s} = (s_x, s_y, s_z)^\top$, fixing the vertical scale to an infinitesimal constant $s_z = \epsilon$ ($\epsilon = 0.01$), while bounding horizontal scales $s_i$ ($i \in \{x, y\}$) via:
\begin{equation}
    s_i = \max \left( s_{\min}, \; \min \left( s_{\max}, \; s_0 + \omega \cdot \sigma_+(\hat{s}_i) \right) \right),
    \label{eq:scale_bound}
\end{equation}
where $\sigma_+(x) = \ln(1 + e^x)$, $\hat{s}_i$ is the raw predicted feature, $s_0$ is the baseline grid scale, $\omega$ is a learnable parameter, and $[s_{\min}, s_{\max}]$ defines the valid spatial extent.

Instead of an unconstrained 4D quaternion in $\text{SO}(3)$, we apply an anisotropic topological constraint. Because the reference plane aligns with the camera trajectory, its local $z$-axis is intrinsically normal to the road manifold. Thus, we parameterize rotation in $\text{SO}(2)$ by regressing a yaw angle $\theta$ around the normal vector, analytically constructing a unit quaternion $\mathbf{q} \in \mathbb{R}^4$ as:
\begin{equation}
    \mathbf{q} = \left[ \cos\frac{\theta}{2}, \; 0, \; 0,\; \sin\frac{\theta}{2}  \right]^\top.
    \label{eq:so2_quat}
\end{equation}
This guarantees a valid unit norm ($\lVert \mathbf{q} \rVert_2 = 1$) without numerical normalization, ensuring every primitive remains locally tangent to the road surface.
While locking $s_z = \epsilon$ and restricting rotations to $\text{SO}(2)$ seemingly assumes a locally horizontal surface, this design does not induce "staircase artifacts" on sloped terrains. Because our trajectory-guided meshgrid possesses a dense micro-scale spatial resolution ($0.05\,\text{m}$ per anchor) and horizontal primitive scales are bounded to overlap ($s_{\max} = 0.4\,\text{m}$), any vertical elevation delta $\Delta Z$ across a slope is distributed over sub-pixel intervals. Furthermore, the exponential decay and volumetric alpha-blending of overlapping Gaussian kernels mathematically interpolate these micro-steps into a smooth, continuous surface during differentiable rasterization. Crucially, this parametric constraint acts as a strong inductive bias, preventing primitives from degenerating into vertical floaters on textureless asphalt.

\textbf{Semantic Attribute Prediction.} 
In parallel, a dedicated semantic head decodes the height-aligned BEV features into semantic logits $l \in \mathbb{R}^N$ for each Gaussian anchor. Here, $N$ denotes the number of predefined categories (e.g., road, lane markings). Instead of a direct projection, we explicitly assign these semantic attributes to the 3D Gaussian primitives. The 3DGS rasterizer then renders these primitives to generate 2D semantic maps. This design ensures that both semantic and physical attributes share the exact same 3D primitives and foundational BEV features. Consequently, our model guarantees strict alignment between the reconstructed 3D physical geometry and the rendered semantic boundaries.

\subsection{Differentiable Rendering \& Multi-Task Supervision}
\label{sec:supervision}

The 3DGS rasterizer projects the decoded surfels onto the target Perspective View. This rasterization process yields a rendered image $\hat{I}$, a depth map $\hat{D}$, and a semantic map $\hat{S}$. We optimize the entire network end-to-end using a multi-task loss:
\begin{equation}
    \mathcal{L}_{total} = \lambda_{rgb}\mathcal{L}_{RGB} + \lambda_{depth}\mathcal{L}_{Depth} + \lambda_{sem}\mathcal{L}_{Semantic}
\end{equation}
Crucially, background noise can severely distract the network. To prevent this, we exclusively apply all supervision within a valid road mask $\mathcal{M}$. We define this mask as the intersection of the semantic road prior and the valid rendering opacity ($\hat{\alpha} > 0.05$).

\textbf{Reconstruction Loss ($\mathcal{L}_{RGB}$).} To ensure high-fidelity appearance synthesis while preventing background clutter from dominating gradient updates, we evaluate the photometric error strictly over the valid road domain $\mathcal{M}$. Given the rendered image $\hat{I}$ and ground-truth image $I^*$, the masked reconstruction loss is formulated as:
\begin{equation}
    \mathcal{L}_{RGB} = \frac{1}{|\mathcal{M}|} \sum_{\mathbf{p} \in \mathcal{M}} \left( \lVert \hat{I}_\mathbf{p} - I^*_\mathbf{p} \rVert_2^2 + \gamma \, \mathcal{L}_{\text{lpips}} \left( \hat{I}_\mathbf{p}, I^*_\mathbf{p} \right) \right)
\end{equation}

where $\mathbf{p}$ denotes the 2D spatial pixel coordinate and $\gamma$ is a hyperparameter balancing pixel-wise accuracy and perceptual fidelity.

\textbf{Depth Consistency Loss ($\mathcal{L}_{Depth}$).} Relying solely on RGB gradients causes severe geometric ambiguity on texture-less asphalt. To provide explicit structural regularization, we enforce scale-invariant depth consistency against the dense geometric prior $D^*$. Let $\tilde{D} = (\hat{D} - \mu) / \sigma$ and $\tilde{D}^* = (D^* - \mu^*) / \sigma^*$ denote the zero-mean, unit-variance normalized depth maps within $\mathcal{M}$. The loss is defined as:
\begin{equation}
    \mathcal{L}_{Depth} = \frac{1}{|\mathcal{M}|} \sum_{\mathbf{p} \in \mathcal{M}} \lVert \tilde{D}_\mathbf{p} - \tilde{D}^*_\mathbf{p} \rVert_2^2
\end{equation}
where $\mu, \sigma$ and $\mu^*, \sigma^*$ are the means and standard deviations of $\hat{D}$ and $D^*$ computed strictly over $\mathcal{M}$. This formulation prevents overfitting to inaccurate metric scales while explicitly refining the topographic elevation $\Delta Z$.

\textbf{Semantic Alignment Loss ($\mathcal{L}_{Semantic}$).} We apply a pixel-wise Cross-Entropy (CE) loss between the rendered semantic probabilities $\hat{S}$ (obtained via a Softmax activation over the rendered logits) and the ground-truth labels $S_{GT}$. This loss aligns the decoded 3D primitives with scene semantics and sharpens physical road boundaries. We utilize a dataset-provided semantic mask $\mathcal{M}_{sem}$ for this supervision. Specifically, we configure the CE formulation to explicitly ignore the invalid background class index ($0$):
\begin{equation}
    \mathcal{L}_{Semantic} = \frac{1}{|\mathcal{M}_{sem}|} \sum_{p \in \mathcal{M}_{sem}} \text{CE}\left(\hat{S}(p), S_{GT}(p)\right)
\end{equation}

\section{Experiments}
\label{sec:experiments}

\begin{figure*}[t]
  \centering
  \includegraphics[width=\textwidth]{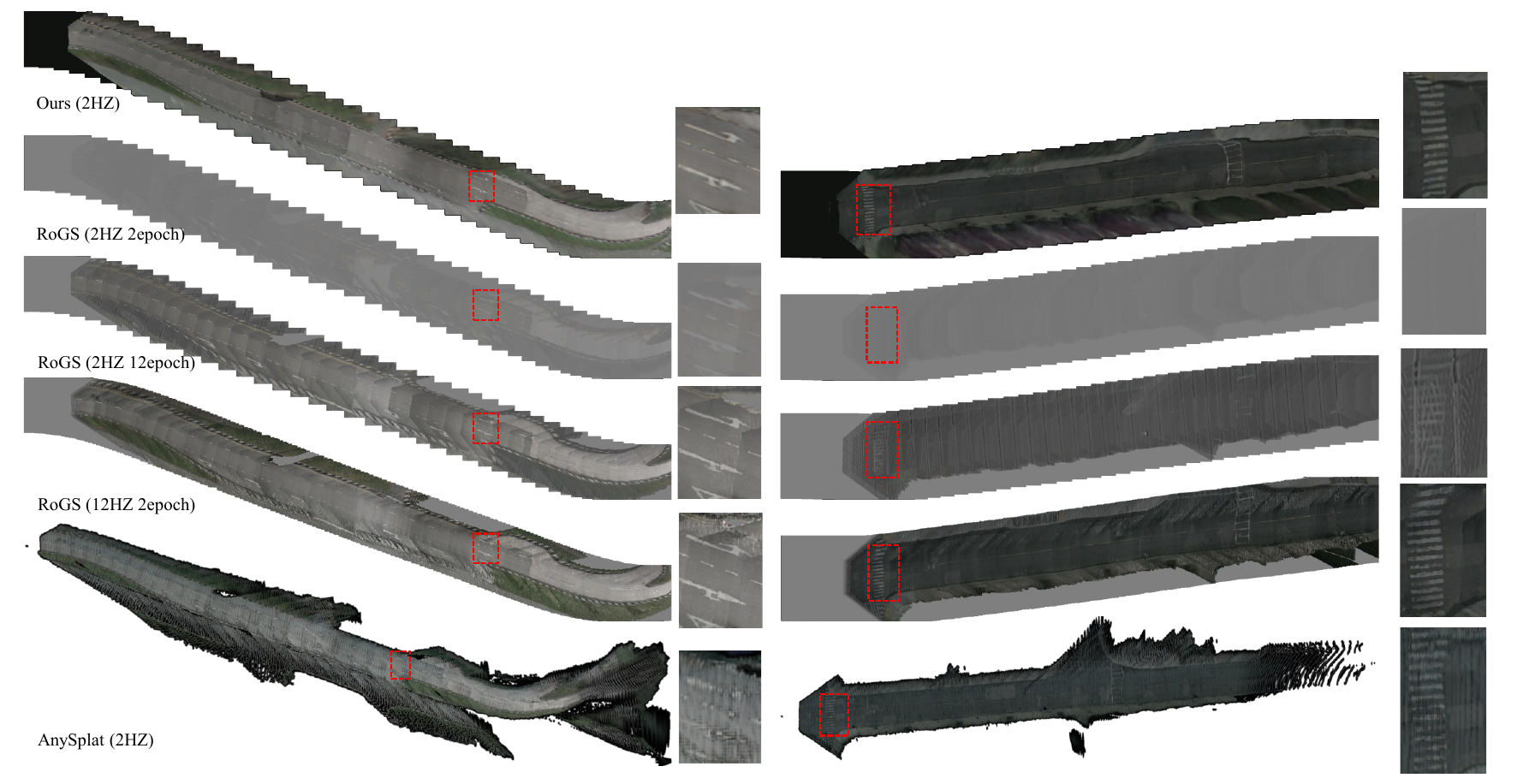}
  \caption{Qualitative comparison. As shown in the zoomed-in patches, RoadSplat preserves crisp road details while eliminating baseline artifacts and structural voids.}
  \label{fig:comparison}
\end{figure*}

\subsection{Experimental Setup}

\textbf{Datasets and Annotations.} 
We evaluate our proposed RoadSplat on the renowned nuScenes dataset ~\cite{caesar2020nuscenes}. This dataset encompasses 850 complex urban driving scenes, each featuring a 20-second video clip annotated at 2 Hz. Following the standard protocol, we partition the dataset into 700 scenes for training and 150 for validation. Since the original dataset lacks dense pixel-wise semantic labels for road surfaces, we employ Mask2Former with a SwinL backbone to generate semantic pseudo-labels~\cite{cheng2022masked,liu2021swin}. This provides reliable ground-truth supervision for our semantic rendering head.

\textbf{Evaluation Metrics.} We evaluate novel view rendering via Peak Signal-to-Noise Ratio (PSNR) and semantic accuracy via mean Intersection over Union (mIoU). Due to extreme LiDAR sparsity, dropout, and measurement noise at grazing angles on flat asphalt, direct point cloud metrics (e.g., Chamfer Distance) are notoriously unreliable for evaluating thin road topologies~\cite{feng2024rogs, peng2025magicroad}. Since RoadSplat enforces strict geometric-semantic coupling on a shared surfel representation, multi-view PSNR and mIoU serve as rigorous mathematical proxies for underlying 3D structural integrity. We also qualitatively assess BEV spatial continuity and precision.

\textbf{Baselines.} We benchmark RoadSplat against state-of-the-art optimization-based and feed-forward paradigms at a standardized $518 \times 280$ resolution. For optimization, we evaluate RoGS~\cite{feng2024rogs} under three configurations: sparse 2 Hz (2 epochs), dense 12 Hz (2 epochs), and extended convergence (2 Hz, 12 epochs). For feed-forward, we evaluate AnySplat~\cite{jiang2025anysplat} strictly on sparse 2 Hz sequences without per-scene fitting. To maintain fairness, we exclude AnySplat from quantitative tables because it models unconstrained full scenes without explicit road semantics; applying ad-hoc cropping forcibly alters its primitive distribution, so we assess its structural integrity via qualitative visual analysis. Furthermore, because single-frame models like BEV-GS~\cite{wu2025bev} lack cross-frame temporal recurrence and suffer from trajectory drift over continuous sequences, our benchmark focuses on continuous modeling paradigms. Following established protocols~\cite{feng2024rogs, peng2025magicroad}, quantitative evaluations are conducted on a standardized subset of 10 diverse nuScenes validation scenes.

\textbf{Implementation Details.} 
We implement the proposed RoadSplat using PyTorch and train the network end-to-end for $30,000$ iterations with a total batch size of 16. The training process is executed on a cluster of 16 PPU-ZW810E GPUs and takes approximately 40 hours to converge. For the spatial configuration, we define the $XY$-plane grid resolution as 0.05 meters per anchor, and the vertical sampling pillar consists of 11 discrete points. We empirically set the loss balancing weights to $\lambda_{rgb} = 1.0$, $\lambda_{depth} = 0.1$, $\lambda_{sem} = 0.05$, and the LPIPS weight $\gamma = 0.1$. The horizontal scale bounds for Gaussian primitives are set to $\text{min} = 0.01$ and $\text{max} = 0.4$, while the vertical scale remains fixed at $\epsilon = 0.01$.

\subsection{Comparison with State-of-the-Art}
\begin{figure*}[t]
  \centering
  \includegraphics[width=\textwidth]{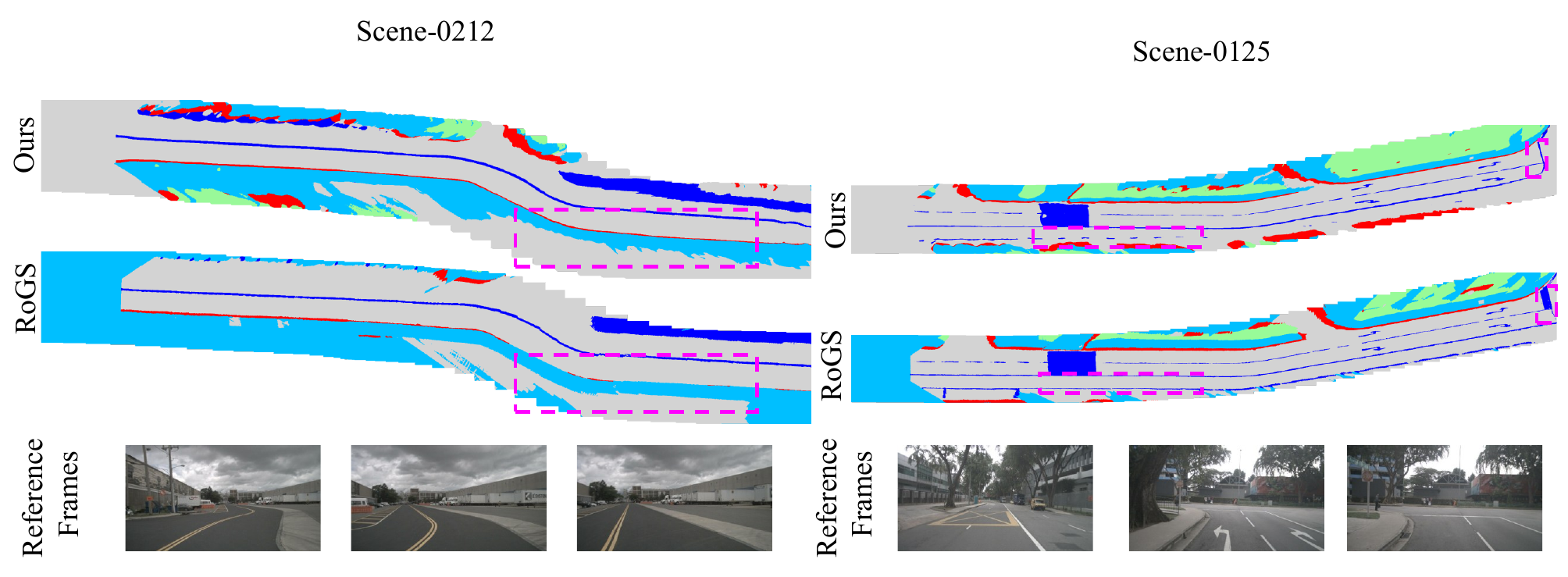}
  \caption{Semantic rendering comparisons. Left: Our method reconstructs continuous, clear road curbs, whereas RoGS fails at boundary semantics. Right: RoadSplat accurately recovers dashed lane lines, which RoGS erroneously blends into solid lines.}
  \label{fig:sem_comparison}
\end{figure*}
\begin{figure}[t]
    \centering
    \includegraphics[width=\linewidth]{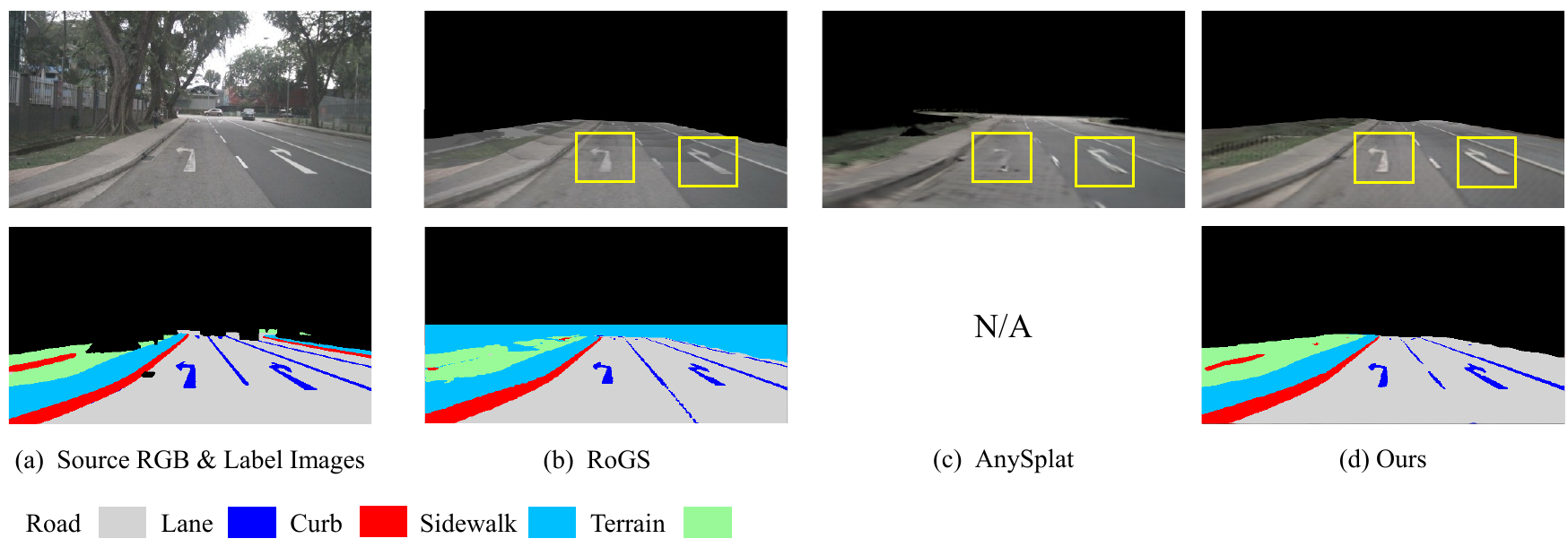}
    \caption{RGB and semantic reconstruction comparison.The yellow boxes highlight that RoadSplat captures finer details than the RoGS and Anysplat.}
    \label{fig:pv_com}
\end{figure}

\textbf{Quantitative Results.} The quantitative results, averaged across the 10 representative evaluation scenes from the established protocol, are summarized in Table~\ref{tab:sota_comparison}. Overall, RoadSplat consistently achieves state-of-the-art performance under the strictly identical sparse input setting (2 Hz), while fundamentally redefining the accuracy-efficiency trade-off in road surface reconstruction.

For general feed-forward baselines like AnySplat, standard quantitative metric comparisons are conceptually misaligned. Because AnySplat models unconstrained full scenes without explicit road semantics or physical bounds, its primitives overfit perspective views with dense floaters and require non-trivial post-processing to extract BEV road topologies. Thus, Table~\ref{tab:sota_comparison} excludes general full-scene methods; instead, we evaluate their structural consistency strictly via qualitative visual analysis.

When comparing optimization-based paradigms, RoGS exposes a severe, fatal dilemma between rendering fidelity and computational latency. Under a constrained time budget (2 Hz, 2 epochs; 8.61 s), RoGS nominally reaches a 0.56 mIoU but completely collapses in rendering fidelity, yielding a catastrophically degraded PSNR of 17.61 dB. This indicates an inherent failure to fit valid physical textures without iterative convergence. To rescue this photometric collapse and approach a rendering quality comparable to ours (21.78 dB vs.\ our 22.25 dB), RoGS is forced to increase its input density to 12 Hz and extend its optimization budget. However, this adjustment inflates its processing time to 22.61 s---more than $2.4\times$ slower than our method---while its semantic mIoU paradoxically drops to 0.55 due to the trade-off between photometric fitting and semantic boundary preservation in unconstrained Gaussian paradigms.

In stark contrast, RoadSplat shatters this latency-quality bottleneck. By bypassing per-scene optimization and embedding a strong meshgrid prior, our method achieves superior rendering fidelity (22.25 dB) and the highest semantic alignment (0.56 mIoU) within just 9.36 s per 20-second sequence (40 frames at 2 Hz) in a single forward pass, equating to an efficient inference speed of approximately 0.23 s per frame ($\sim$4.3 FPS). In other words, RoadSplat delivers state-of-the-art reconstruction quality in a timeframe where optimization-based baselines produce unusable, unconverged artifacts, while running orders of magnitude faster than fully converged fittings. Crucially, while RoGS relies on ground-truth semantic masks during per-scene fitting, RoadSplat directly decodes artifact-free semantics from raw RGB images end-to-end. Furthermore, we note that across both paradigms, semantic alignment converges near $0.56\text{ mIoU}$. This saturation is driven by the inherent noise ceiling of the 2D pseudo-labels generated by Mask2Former rather than spatial resolution limits of our $0.05\text{ m}$ BEV grid. Remarkably, our framework matches this supervisory upper bound in a single forward pass without per-scene overfitting.

\begin{table*}[t]
  \centering
  \caption{Quantitative comparison on 10 representative nuScenes validation scenes. $\uparrow$: higher is better; $\downarrow$: lower is better. Best results under the strictly identical sparse input setting (2 Hz) are highlighted in \textbf{bold}.}
  \resizebox{\textwidth}{!}{
  \begin{tabular}{llccccc}
    \toprule
    Method & Paradigm & Input Freq. (Hz) & Opt. Epochs & Inference Time (s) $\downarrow$ & PSNR $\uparrow$ & mIoU $\uparrow$ \\
    \midrule
    RoGS & Optimization & 2 & 2 & \textbf{8.61} & 17.61 & 0.56 \\
    RoGS & Optimization & 12 & 2 & 22.61 & 21.78 & 0.55 \\
    \textbf{RoadSplat (Ours)} & \textbf{Feed-forward} & $\mathbf{2}$ & \textbf{-} & 9.36 & \textbf{22.25} & $\mathbf{0.56}$  \\
    \bottomrule
  \end{tabular}
  }
  \label{tab:sota_comparison}
\end{table*}
\begin{table}[t]
  \centering
  \caption{Comprehensive ablation studies on the nuScenes dataset. \textbf{(a) Core Components}: impact of independently removing architectural modules. \textbf{(b) Pillar Configurations}: sensitivity to vertical sampling points and search range. Our default configuration (\textbf{RoadSplat}) is highlighted in \textbf{bold}.}
  \resizebox{0.95\linewidth}{!}{
  \begin{tabular}{lcc}
    \toprule
    \multicolumn{3}{c}{\textbf{(a) Ablation on Core Components}} \\
    \midrule
    Model Variant & PSNR $\uparrow$ & mIoU $\uparrow$ \\
    \midrule
    w/o Depth Supervision & 21.87 & 0.55 \\
    w/o Temporal Fusion & 19.19 & 0.51 \\
    w/o Pillar Sampling & 22.00 & 0.55 \\
    \midrule
    \midrule
    \multicolumn{3}{c}{\textbf{(b) Ablation on Pillar Configurations (Points, Range)}} \\
    \midrule
    Sampling Setting & PSNR $\uparrow$ & mIoU $\uparrow$ \\
    \midrule
    1 pt, $\pm 0.4$m & 21.29 & 0.55 \\
    11 pts, $\pm 0.2$m & 22.00 & 0.55 \\
    21 pts, $\pm 0.2$m & 21.96 & 0.55 \\
    \midrule
    \textbf{Full Model (11 pts, $\pm$0.4m)} & \textbf{22.25} & \textbf{0.56} \\
    \bottomrule
  \end{tabular}
  }
  \label{tab:comprehensive_ablation}
\end{table}
\textbf{Qualitative Analysis.} Visualizing the explicitly rendered geometric surfaces and BEV semantic outputs further highlights the structural advantages of RoadSplat (as shown in Figure~\ref{fig:comparison} and Figure~\ref{fig:sem_comparison}). Optimization-based methods like RoGS, particularly under sparse 2 Hz settings with limited epochs, exhibit visible ``floaters'' and sinkholes on the road surface due to the under-constrained nature of standard Gaussian primitives. AnySplat similarly suffers from blurry semantic boundaries and patchy geometric artifacts in regions further from the camera trajectory. 

In contrast, our meshgrid-anchored surfels enforce strict local continuity. The height-adaptive pillar sampling effectively resolves elevation ambiguity, ensuring that the reconstructed asphalt remains topologically smooth and visually consistent even under extreme scale variations and weak photometric textures.

\subsection{Ablation Studies}
\label{sec:ablation}

Table~\ref{tab:comprehensive_ablation}a details our ``leave-one-out'' ablation study on the nuScenes validation set.

\textbf{w/o Depth Supervision.} Without $\mathcal{L}_{Depth}$, ambiguous photometric supervision on texture-less asphalt causes primitives to overfit the perspective view and drift from the true road surface. This geometric instability degrades both PSNR (22.25 $\rightarrow$ 21.87) and mIoU (0.56 $\rightarrow$ 0.55).

\textbf{w/o Temporal Fusion.} Disabling the recurrent fusion module prevents historical BEV feature aggregation, making the model highly vulnerable to dynamic occlusions. Relying strictly on single-frame observations severely drops PSNR (22.25 $\rightarrow$ 19.19) and mIoU (0.56 $\rightarrow$ 0.51), introducing noticeable temporal flickering.

\textbf{w/o Pillar Sampling.} Removing height-adaptive sampling enforces a strictly planar assumption ($\Delta Z = 0$). Failing to model vertical road variations (e.g., slopes, curbs) causes spatial feature misalignment, reducing PSNR (22.25 $\rightarrow$ 22.00) and mIoU (0.56 $\rightarrow$ 0.55).

\textbf{Pillar Sampling Configurations.} 
Table~\ref{tab:comprehensive_ablation}b evaluates the sensitivity of vertical sampling points and search range. Overly sparse sampling (1 point) degenerates the representation into a near-planar approximation, severely degrading PSNR (21.29) and mIoU (0.55). Restricting the search range (e.g., $\pm 0.2$m) similarly limits the network's capacity to capture fine-grained elevation changes like curbs. Conversely, increasing sampling resolution beyond 11 points (e.g., to 21) yields saturated gains. Our balanced default configuration (11 points, $\pm 0.4$m) achieves the optimal trade-off between geometric expressiveness and computational efficiency.

\section{Conclusions}
We present RoadSplat, a fully feed-forward 3D Gaussian Splatting framework for high-fidelity road surface reconstruction. To mitigate geometric fragmentation on texture-less asphalt, we introduce structured Meshgrid Gaussians. By anchoring primitives to a trajectory-guided grid and applying Dynamic Height Refinement---via height-adaptive pillar sampling and temporal fusion---RoadSplat effectively resolves elevation ambiguities to recover continuous 3D topologies. Evaluations on nuScenes demonstrate state-of-the-art rendering fidelity and semantic-structural alignment. Crucially, RoadSplat operates in a single forward pass, orders of magnitude faster than optimization-based methods. Key future directions include: \textbf{(1)} extending the architecture to natively support \textbf{surround-view (multi-V) systems} for holistic 360$^\circ$ BEV modeling; \textbf{(2)} fusing active sensors (\textbf{Radar or sparse LiDAR}) to enhance geometric robustness against adverse weather; and \textbf{(3)} incorporating joint pose-geometry optimization to handle noisy odometry in real-world deployments.


\section*{Acknowledgments}

The authors sincerely thank Chongqing Chang'an Technology Co., Ltd. for providing invaluable technical guidance and experimental platform support throughout this research. We also gratefully acknowledge the financial support from the Science and Technology Innovation Key R$\&$D Program of Chongqing (Grant No. CSTB2025TIAD-STX0029) and the Chongqing Higher Education Teaching Reform Research Key Project (Grant No. 252009).

\newpage
\bibliographystyle{IEEEtran}
\bibliography{references}

\end{document}